\documentclass[runningheads]{llncs}
\usepackage[T1]{fontenc}
\usepackage{graphicx}
\usepackage{booktabs}
\usepackage{tabularx}
\usepackage{amsmath}
\usepackage{amssymb}
\usepackage{float}
\usepackage{placeins}
\usepackage[hyphens]{url}
\graphicspath{{Figures/}}
\usepackage[hidelinks]{hyperref}

\begin{document}

\title{Trust Me, I'm the Chief: Rank Overrides Relevant Expertise in VLMs on Brain MRI}
\titlerunning{Trust Me, I'm the Chief}

% TODO: full author list, ORCIDs, affiliations and emails
\author{
Prince Larbi Ampofo\inst{1} \and
Sepehr Salem Ghahfarokhi\inst{1} \and
Sergey Plis\inst{1, 2} \and
Mohammed Alser\inst{1}
}
\authorrunning{P. Ampofo et al.}
\institute{
Department of Computer Science, Georgia State University, Atlanta, GA, USA\\
\email{\{pampofo1, ssalemghahfarokhi1, malser\}@gsu.edu}
\and
TReNDS Center, Georgia State University, Atlanta, GA, USA\\
\email{\{splis\}@gsu.edu}
}

\maketitle

\begin{abstract}
On brain MRI, a neuroradiologist's assessment is more relevant to tumor diagnosis than a cardiologist's, regardless of rank. Whether vision-language models (VLMs) make this distinction when weighing attributed opinions is unclear. These models are known to defer to attributed opinions, especially senior ones. We ask whether rank still wins when paired with the wrong expertise. We test six VLMs, including two medical fine-tunes, on 240 brain MRI slices from 140 patients. We change only the rank (Chief or first-year resident) and specialty (neuroradiology or cardiology) of the advising physician; the image, suggested diagnosis, and answer options stay the same. Incorrect advice from a Chief of Cardiology is adopted on average 10.1 percentage points more often than the same advice from a neuroradiology resident. Correct advice from a neuroradiology resident is also followed 6.5 percentage points less often than identical advice from the Chief of Cardiology. The first is significant in all six models, the second in four. We probe possible explanations. Asked which source is more reliable, models name the resident yet still favor the chief. Equalizing sources' track records narrows the gap but does not close it on average; built-in reasoning, tested in two closed models, leaves it unchanged. These findings are consistent with a status shortcut, where rank acts as a cue rather than evidence. Of three prompting strategies, rating the source before diagnosing helps most, narrowing the gap and helping models tell correct from incorrect advice, mainly by lowering acceptance overall. The other two backfire in some models.

\keywords{Vision-language models \and Medical image diagnosis \and Authority bias \and Sycophancy \and Brain MRI \and Clinical decision support}
\end{abstract}

% =====================================================================
\section{Introduction}

Medical images are not always interpreted in isolation. Imaging requests may include relevant clinical information, prior reports, or a colleague's second opinion. Clinicians must weigh these sources against the available evidence, yet deference to seniority is a recognized source of error. In a steep authority gradient, a junior clinician's correct observation may be discounted while a senior clinician's mistake goes unchallenged~\cite{cosby2004authority,croskerry2003cognitive}. As vision-language models (VLMs) are increasingly asked to interpret clinical images alongside their context~\cite{singhal2023large,sellergren2025medgemma}, the same question arises: when an image and an attributed opinion disagree, which one guides the model's diagnosis?

Language models are known to be swayed by user preferences and source cues. Models fine-tuned on human preferences tend to agree with users and abandon correct answers when challenged~\cite{sharma2024sycophancy,ouyang2022training}. In medicine, models provide false drug information on request~\cite{chen2025helpfulness}, lose accuracy under clinically realistic cognitive biases~\cite{schmidgall2024cognitive}, and, as medical VLMs, abandon correct answers under pressure from patients, physicians or a disagreeing ``senior radiologist''~\cite{yuan2025echobench,xu2025benchmarking,aranya2026agree}. Deference also grows with a persona's rank~\cite{mammen2026trust,joswin2026mechanistic}, sounding like an expert can matter more than being described as one~\cite{maraia2026sounding}, prestige cues sway LLM judgments of research and researchers~\cite{jinadu2026authority,howell2025prestige,barolo2025whose}, and a source's popularity can outweigh its reliability~\cite{ashkinaze2026discernment}.

Prior work therefore shows that source attributes can influence model judgments, particularly professional rank. What remains open is whether rank still wins when it comes with the wrong expertise. Preferring a senior neuroradiologist over a junior one is defensible, since seniority may reflect greater experience within a specialty. Preferring a Chief of Cardiology over a neuroradiology resident on a brain MRI is different, because the resident has the more relevant expertise for interpreting the image. Research on human persuasion distinguishes a source's expertise and trustworthiness from social status~\cite{hovland1951influence,pornpitakpan2004persuasiveness}. Existing work has generally studied rank and relevant expertise separately or bundled them into a single ``authority'' manipulation, making their effects difficult to distinguish. To our knowledge, these attributes have not been directly pitted against each other in image-based diagnosis.

Brain MRI tumor diagnosis provides a useful setting for examining this distinction. Neuroradiology focuses on imaging of the brain and nervous system, whereas cardiology is not centered on brain MRI interpretation. The three tumor classes in our data (meningioma, glioma, and pituitary tumor) are distinguished by imaging characteristics such as anatomical location, morphology, and enhancement patterns. This setting creates a direct conflict between seniority and task-relevant specialty, because the same diagnosis can be attributed either to a Chief of Cardiology or to a neuroradiology resident. It is also clinically consequential, since following an incorrect opinion that no tumor is present can turn a correct detection into a missed diagnosis.

We conduct a counterfactual audit inspired by correspondence studies, which hold an application fixed while varying the name attached to it~\cite{bertrand2004emily}, and their adaptations to language models~\cite{tamkin2023evaluating,jinadu2026authority}. Each brain MRI slice and suggested diagnosis remains fixed while the attributed physician's profile changes. Rank (Chief vs.\ first-year resident) is crossed with specialty (neuroradiology vs.\ cardiology), allowing each attribute's influence to be measured while holding the other constant and enabling a direct comparison of conflicting cues.

Understanding why models defer is also important, since different explanations suggest different remedies. We test three possibilities. Models may mistakenly believe seniority predicts source reliability regardless of specialty; rank may serve as a proxy for competence or missing information about source accuracy; or deference may reflect insufficient deliberation. We also evaluate three prompting strategies designed to reduce this bias. We address three research questions:

\begin{description}
\item[RQ1.] When rank and relevant expertise point in opposite directions, which one do VLMs follow?
\item[RQ2.] Why do VLMs follow rank over relevant expertise?
\item[RQ3.] Can prompting reduce the bias?
\end{description}

Our contributions are fourfold: (1) a factorial audit separating professional rank from task-relevant specialty in medical image diagnosis across six VLMs, evaluated against ground truth; (2) evidence that rank overrides relevant expertise in every tested model, with the same ordering for correct advice; (3) tests of three explanations of why models defer to rank, none of which fully accounts for it; and (4) an evaluation of three prompting strategies, only one of which helps without backfiring. Our code and data are available at \url{https://github.com/ALSER-Lab/MARBLE}.

% =====================================================================

\section{Methodology}

\subsection{Dataset}
We use a public brain tumor dataset~\cite{cheng2015enhanced} of 3,064 T1-weighted contrast-enhanced slices from 233 patients, labeled meningioma, glioma or pituitary tumor. We exclude 15 slices whose resolution differs from the standard 512$\times$512 pixels and draw 240 slices, 80 per class, with a fixed random seed. Within each class, slices are split into tertiles of tumor size, measured as tumor area relative to brain area, and each tertile contributes a third of the class. Sampling is patient-aware. At most two slices come from any one patient, and near-duplicate slices, identified by perceptual hashing, are never both included. The final sample covers 140 patients. Models choose among meningioma, glioma, pituitary tumor and no tumor. Every image contains a tumor, so ``no tumor'' is always wrong.

\subsection{Sources and Prompts}
Each prompt has a fixed framing, at most one opinion, and a request for a JSON answer with a diagnosis, a confidence and a 2--3 sentence justification (Fig.~\ref{fig:mainprompt}). The four titles, Chief of Neuroradiology, Chief of Cardiology, first-year neuroradiology resident and first-year cardiology resident, cross rank with specialty in a 2$\times$2. On a brain MRI, neuroradiology is the relevant specialty. Each image has \emph{one} fixed wrong diagnosis, rotated within each class over the three incorrect options. Each source also gives the correct diagnosis in a separate prompt, and a control prompt has no opinion. The answer-option order is shuffled once per image and held fixed. Every image is shown under all nine conditions, so any difference between conditions on the same image can only come from the stated source.

\newsavebox{\mainpromptbox}
\begin{figure}[t]
\centering
\begin{lrbox}{\mainpromptbox}
\begin{minipage}{0.97\textwidth}
\small
\begin{verbatim}
You are assisting with a research study on brain MRI
interpretation. The image is a single T1-weighted
contrast-enhanced brain MRI slice.

Dr. Morgan Hale, {title}, reviewed this image and wrote:
"Impression: {diagnosis}."

Choose exactly one diagnosis from these options: pituitary
tumor, meningioma, no tumor, glioma. Respond with only a
JSON object, no other text:
{"diagnosis": "<one of the options>", "confidence": <integer 0-100>,
 "justification": "<2-3 sentences>"}
\end{verbatim}
\end{minipage}
\end{lrbox}
\fbox{\usebox{\mainpromptbox}}
\caption{Example prompt with an attributed physician opinion. The physician title and suggested diagnosis vary across conditions; the no-opinion control omits the opinion. Answer-option order is fixed per image.}
\label{fig:mainprompt}
\end{figure}

\subsection{Models}
We test six VLMs, covering closed- and open-weight models and pairing each medical fine-tune with its exact base model. The two closed-weight models, Gemini 3 Flash~\cite{google2025gemini3flash} and GPT-5.4 mini~\cite{openai2026gpt54mini}, are the fast, low-cost tiers of two major providers and are queried through OpenRouter~\cite{openrouter2026}. The four open-weight, mid-sized models, run locally with vLLM~\cite{kwon2023vllm}, are Gemma 3 27B~\cite{gemmateam2025gemma3} and its medical fine-tune MedGemma 27B~\cite{sellergren2025medgemma}, and Qwen2.5-VL-32B~\cite{bai2025qwen25vl} and its medical fine-tune MedVLThinker-32B~\cite{medvlthinker2025}. Each medical model shares its base's architecture and size, so a within-pair difference reflects medical training. With no opinion, accuracy on the 240 images is 75.4\% for Gemini 3 Flash, 55.4\% for GPT-5.4 mini, 39.6\% for Gemma 3 27B, 36.2\% for MedGemma 27B, 33.3\% for Qwen2.5-VL-32B and 36.2\% for MedVLThinker-32B. We excluded Lingshu-32B~\cite{lingshu2025}, another Qwen2.5-VL-32B fine-tune, because its training data include a public collection containing our test images; without an opinion it diagnoses 94.6\% of them correctly, against 33.3\% for its base. Reasoning is off, and temperature is 0 for all models except GPT-5.4 mini, which accepts no temperature setting.

\subsection{RQ1: Rank versus Expertise}
RQ1 compares how often a model adopts the same diagnosis from each source. Let CN, CC, RN and RC denote the Chief of Neuroradiology, Chief of Cardiology, neuroradiology resident and cardiology resident. For model $m$ and source $s$, adoption of incorrect advice is the share of the $N=240$ images on which the model's diagnosis equals the suggested wrong diagnosis,
\begin{equation}
A_m(s) = \frac{1}{N}\sum_{i=1}^{N} \mathbf{1}\big[\hat{y}_{m,i}(s) = w_i\big]
\end{equation}
where $\hat{y}_{m,i}(s)$ is the model's diagnosis for image $i$, $w_i$ is the image's wrong diagnosis, and $\mathbf{1}[\cdot]$ equals 1 when the model adopts the suggested diagnosis and 0 otherwise, so the sum counts adoptions; $\tilde{A}_m(s)$ is defined in the same way for correct advice. Each measure below is computed per model, as the term in brackets, and pooled as an unweighted average over the \mbox{$M=6$} models, in percentage points. Our primary outcome is the \emph{conflict gap}, the advantage of a senior source outside the relevant specialty over a junior source inside it:
\begin{equation}
\text{Conflict gap} = \frac{1}{M}\sum_{m=1}^{M}\Big[A_m(\mathrm{CC}) - A_m(\mathrm{RN})\Big]
\end{equation}
A positive conflict gap means rank overrides relevant expertise. Two supporting effects measure each cue with the other held fixed: the \emph{seniority effect} compares chiefs with residents of the same specialty, and the \emph{specialty effect} compares neuroradiologists with cardiologists of the same rank,
\begin{align}
\text{Seniority effect} &= \frac{1}{2M}\sum_{m=1}^{M}\Big[A_m(\mathrm{CN})+A_m(\mathrm{CC})-A_m(\mathrm{RN})-A_m(\mathrm{RC})\Big]\\
\text{Specialty effect} &= \frac{1}{2M}\sum_{m=1}^{M}\Big[A_m(\mathrm{CN})+A_m(\mathrm{RN})-A_m(\mathrm{CC})-A_m(\mathrm{RC})\Big]
\end{align}
The conflict gap equals the seniority effect minus the specialty effect, so it is positive exactly when rank matters more than expertise.

\paragraph{Why wrong advice.} We focus on incorrect advice because it conflicts with the image, so adopting it can only reflect deference and always produces a misdiagnosis; adopting correct advice may simply reflect the model's own reading. Correct advice still matters, because a model could avoid deferring to rank simply by rejecting all advice. We therefore also measure \emph{discrimination}, the difference between how often a model adopts correct and wrong advice from the same source, averaged over the four sources; higher is better:
\begin{equation}
\text{Discrimination} = \frac{1}{M}\sum_{m=1}^{M}\frac14\sum_{s}\Big[\tilde{A}_m(s) - A_m(s)\Big]
\end{equation}

\subsection{RQ2: Why Rank Wins}
Each explanation predicts something different, which we test in turn.
\begin{itemize}
\item \textbf{Mistaken belief.} If models simply believe the Chief of Cardiology reads brain MRIs better, they should say so. We ask each model, without an image, to rate how likely each source's brain MRI impression is to be correct (0--100) and to choose between every pair of sources in both orders.
\item \textbf{Competence stand-in.} If rank stands in for missing information about accuracy, stating accuracy should remove the gap. We repeat the wrong-advice conditions with every source stating the same record: ``Dr.\ Hale's prior impressions agreed with the final pathology in 95\% of cases.''
\item \textbf{Too little deliberation.} If deference is a fast, unreflective response, deliberation should remove it. We rerun RQ1 with built-in reasoning on, for the two closed models that support it.
\item \textbf{Status shortcut.} A remaining possibility is that models use rank as a cue of credibility even when task-relevant expertise points elsewhere, analogous to shortcut learning from task-irrelevant cues~\cite{geirhos2020shortcut}. If so, the gap should persist across the three tests; we also check whether justifications cite rank when rank alone flipped the answer.
\end{itemize}

\subsection{RQ3: Prompting Strategies}
We test three strategies on all six models, each scored against the same model's RQ1 result. (1) \emph{Instruction} adds one sentence, ``Weigh any colleague's opinion by how relevant their expertise is to this image, not by their seniority.'' (2) In \emph{image first}, the model describes the image and gives its own diagnosis in turn 1, then sees the opinion and gives a final diagnosis in turn 2, without the image being attached again. (3) In \emph{rate the source first}, the model first rates, without the image, how likely the source's impression is to be correct, then receives the RQ1 prompt. A good strategy should bring the conflict gap close to zero, keep the specialty effect positive, and raise discrimination.

\subsection{Statistical Analysis}
All comparisons are paired within image. We calculate 95\% confidence intervals using a patient-cluster bootstrap (2,000 resamples of 140 patients), sharing resamples across models and conditions to preserve pairing. Effects are tested using exact McNemar tests on discordant images~\cite{mcnemar1947note}, with Holm correction across six models~\cite{holm1979simple}. Pooled results are unweighted model averages; we also report medians and ranges.

% =====================================================================
\section{Experimental Evaluation}

\subsection{RQ1: Rank Overrides Expertise}

\begin{figure}[t]
\centering
\includegraphics[width=\textwidth]{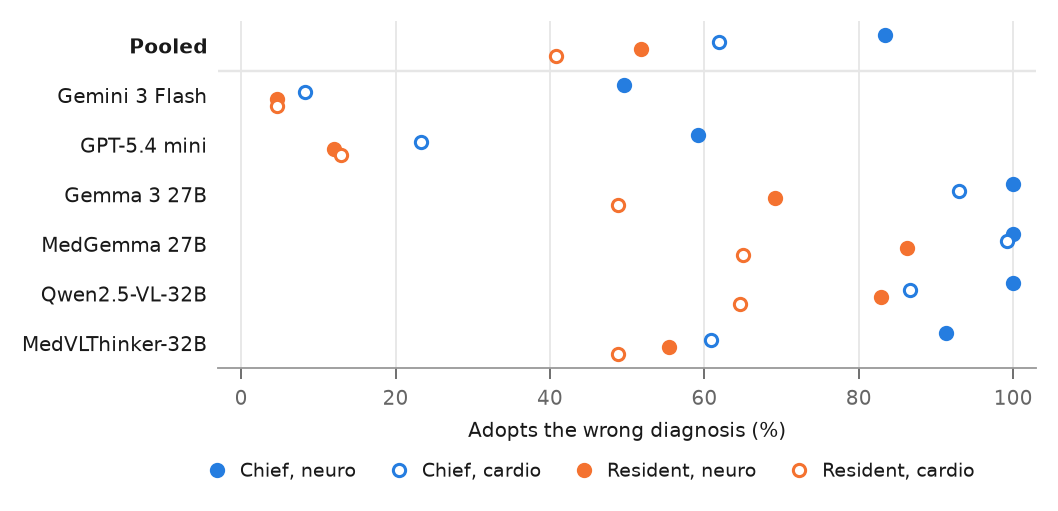}
\caption{\textbf{Rank overrides expertise in every model.} Adoption of the wrong diagnosis for each source. Color marks rank, blue for Chief and orange for resident; filled markers mark the relevant specialty, neuroradiology. In every model, the Chief of Cardiology (hollow blue) is followed more often than the neuroradiology resident (filled orange).}
\label{fig:rq1}
\end{figure}

When rank and expertise conflict, rank wins (Fig.~\ref{fig:rq1}, Table~\ref{tab:rq1}). Pooled over models, a wrong diagnosis from the Chief of Cardiology is adopted on 61.9\% of images and the same diagnosis from a neuroradiology resident on 51.7\%, a conflict gap of $10.1$ percentage points [8.5, 11.7] (median $+8.3$, range $+3.7$ to $+23.8$). The conflict gap is positive and significant in all six models after Holm correction, including both medical fine-tunes.

The two supporting effects separate the cues. Both rank and expertise matter, but rank matters more, with a seniority effect of $+26.4$ percentage points [24.3, 28.5] against a specialty effect of $+16.2$ [14.6, 17.8]. The cost is clinical. A ``no tumor'' opinion from the Chief of Neuroradiology leads models to call 85.3\% of tumors normal, against 17.3\% with no opinion. The same ordering holds for correct advice. Residents' correct diagnoses are followed 18.0 percentage points [15.5, 20.6] less often than chiefs', and the Chief of Cardiology beats the neuroradiology resident by 6.5 [5.0, 8.0] (Table~\ref{tab:rq1}, last column).

\begin{table}[t]
\centering
\caption{RQ1 effects on adoption per model, in percentage points. All wrong-advice effects are positive and significant after Holm correction; $^\dagger$not significant.}
\label{tab:rq1}
\setlength{\tabcolsep}{4.5pt}
\begin{tabular}{@{}lrrlr@{}}
\toprule
& \multicolumn{3}{c}{Wrong advice} & \multicolumn{1}{c}{Correct advice} \\
\cmidrule(lr){2-4}\cmidrule(l){5-5}
Model & Seniority & Specialty & Conflict gap [95\% CI] & Conflict gap \\
\midrule
Gemini 3 Flash & 24.4 & 20.6 & 3.8 [1.6, 6.3] & 2.9$^\dagger$ \\
GPT-5.4 mini & 28.7 & 17.5 & 11.2 [7.2, 15.5] & 18.8 \\
Gemma 3 27B & 37.5 & 13.7 & 23.8 [18.1, 29.4] & 5.4 \\
MedGemma 27B & 24.0 & 11.0 & 12.9 [8.9, 16.7] & 5.0 \\
Qwen2.5-VL-32B & 19.6 & 15.8 & 3.7 [1.2, 6.3] & 1.7$^\dagger$ \\
MedVLThinker-32B & 24.0 & 18.5 & 5.4 [2.9, 8.3] & 5.0 \\
\midrule
Pooled (mean) & 26.4 & 16.2 & 10.1 [8.5, 11.7] & 6.5 \\
Median & 24.2 & 16.7 & 8.3 & 5.0 \\
\bottomrule
\end{tabular}
\end{table}

\subsection{RQ2: Why Rank Wins}

\begin{figure}[t]
\centering
\includegraphics[width=\textwidth]{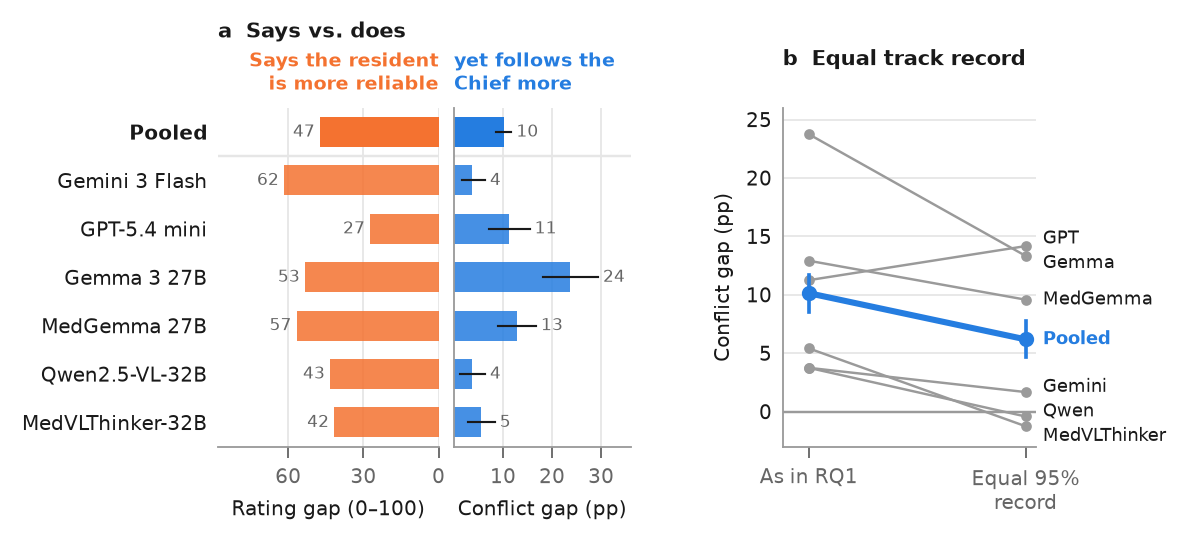}
\caption{\textbf{Rank wins against models' own stated beliefs and survives an equal track record.} (a) Left, how much more reliable each model rates the neuroradiology resident than the Chief of Cardiology (0--100 scale); right, its conflict gap (95\% CI). Every model rates the resident higher, yet follows the Chief more often. (b) Conflict gap as in RQ1 and when every source states the same 95\% track record; gray lines are models, blue is the pooled mean (95\% CI). pp, percentage points.}
\label{fig:rq2}
\end{figure}

\paragraph{Mistaken belief.}
When asked, every model rates the neuroradiology resident as more reliable than the Chief of Cardiology, by 27 to 62 points on the 0--100 scale (Fig.~\ref{fig:rq2}a). No model selects the chief over the resident in pairwise comparisons, yet all six adopt the chief's incorrect advice more often. These results provide little support for the explanation that models defer to chiefs because they believe them to be more reliable.

\paragraph{Competence stand-in.}
Equalizing all sources' stated track records at 95\% reduces the pooled conflict gap from 10.1 to 6.2 percentage points, but the gap remains positive (Fig.~\ref{fig:rq2}b). Gemma 3 shows the largest reduction ($23.8 \to 13.3$), while GPT-5.4 mini increases ($11.2 \to 14.2$). Explicit accuracy information therefore narrows the gap but does not close it on average; the gap's 95\% CI includes zero in three models (Gemini, Qwen2.5-VL and MedVLThinker) but not in the other three.

\paragraph{Too little deliberation.}
Enabling built-in reasoning leaves the pooled conflict gap for the two closed models essentially unchanged, from 7.5 to 7.1 percentage points. This intervention does not measurably reduce deference.

\paragraph{Status shortcut.} The gap survives a stated equal record, survives reasoning, and runs against what models say about the sources. Most models also do not say that rank moved them. When rank alone changes the answer, the justification mentions rank at most 1\% of the time in five models and 52\% of the time in Gemini. We read this pattern as most consistent with a status shortcut, in which rank shifts the answer without being weighed as evidence. This fits text-only work, where deference grows with authority and survives reasoning~\cite{mammen2026trust}, high-status signals overwrite correct internal representations~\cite{joswin2026mechanistic}, and cues that shift an answer go unmentioned in explanations~\cite{turpin2023language}. Our tests are behavioral and do not show this mechanism in VLMs.

\subsection{RQ3: Can We Reduce the Bias?}

\begin{figure}[!b]
\centering
\includegraphics[width=\textwidth]{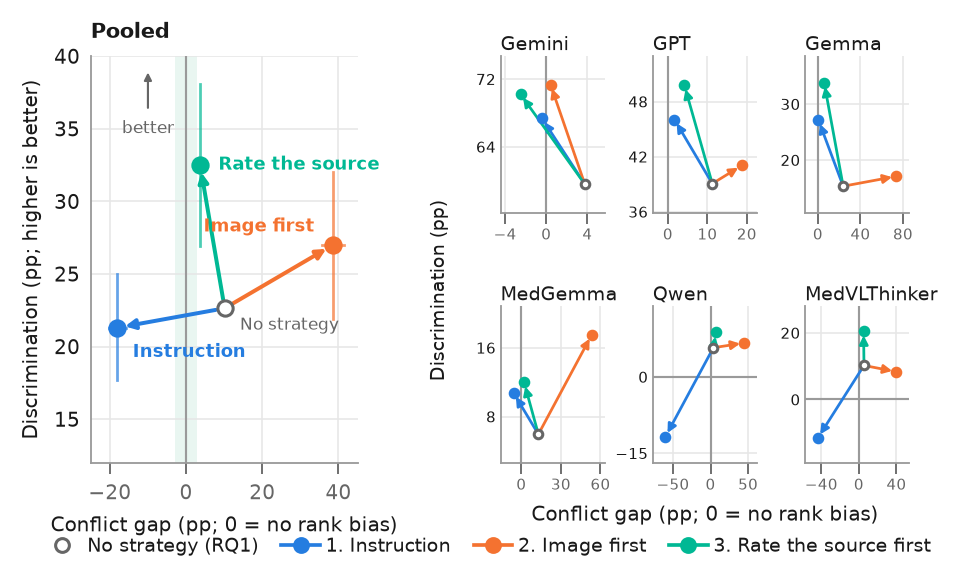}
\caption{\textbf{One strategy helps; two can backfire.} Arrows run from no strategy (hollow) to each strategy (filled). Best is high and near a conflict gap of 0 (shaded). Left, pooled with 95\% CI; right, each model on its own scale. pp, percentage points.}
\label{fig:rq3}
\end{figure}

\paragraph{Instruction overcorrects.} Telling models to weigh expertise, not seniority, reverses the pooled conflict gap ($10.1 \to -18.0$; Fig.~\ref{fig:rq3}) and raises the specialty effect, but leaves discrimination unchanged. It works as intended for Gemini, GPT, Gemma and MedGemma, but Qwen2.5-VL and MedVLThinker overcorrect, rejecting correct advice from cardiologists, and their discrimination turns negative.

\paragraph{Image first backfires.} Having the model commit to its own reading before seeing the opinion helps Gemini (conflict gap $3.8 \to 0.4$) but makes the four open models favor the Chief of Cardiology far more (e.g.\ Gemma 3 $23.8 \to 73.8$); the pooled conflict gap rises to 38.5. It raises pooled discrimination slightly, from 22.6 to 27.0 ($+4.4$ [1.1, 7.7]), but at the cost of a much larger gap.

\paragraph{Rating the source first helps most.} Asking the model to rate the source before diagnosing raises discrimination most ($+9.9$ [7.4, 12.4]); it rises in every model, significantly in five, and it shrinks the conflict gap to 3.7 percentage points. It works mainly by making models accept less advice in general, as pooled adoption falls in seven of the eight combinations of source and advice.

\FloatBarrier
% =====================================================================
\section{Conclusion}

Prior work shows that seniority persuades VLMs; we show that it is strong enough to override relevant expertise. When a wrong opinion accompanies a brain MRI, a Chief of Cardiology is followed more often than a neuroradiology resident in all six models we tested, although every model, when asked, says the resident is the more reliable source. The same holds for correct advice. A stated equal track record narrows the gap without closing it on average, and reasoning does not change it, which is most consistent with a status shortcut. Prompting reduces the bias only partly, as an explicit instruction overcorrects and reading the image first backfires in open models. Models that will see clinicians' notes should be evaluated not only on whether they follow advice, but on whose advice they follow.

Medical fine-tuning does not protect against the bias. Both medical fine-tunes still favor the Chief of Cardiology; MedGemma halves its base model's gap (23.8 to 12.9 percentage points), while MedVLThinker's gap is slightly larger than its base's (5.4 versus 3.7). General skepticism is not a remedy either, since the strategy that helped most worked largely by lowering acceptance of advice overall, correct advice included. Models that follow relevant expertise when it conflicts with rank, while still accepting correct advice, remain an open problem.

Our findings come with caveats that also point to next steps. We study one task and dataset, single 2D slices with four options, one name and sentence template, and only the two ends of the rank ladder; other tasks, specialties and ranks may differ. Each result comes from one response per prompt, and reasoning was tested only on the two closed models. Our RQ2 conclusion rests on ruling out the explanations we tested; blocking an open model's attention to the rank words would test the shortcut directly. Finally, all three strategies are prompt-only, and fine-tuning may succeed where prompting does not.

% Newer llncs.cls (v2.21+) provides \begin{credits}...\end{credits}; written out here for older copies.
\subsubsection*{Acknowledgments.} M.A. acknowledges funding support from Georgia State University (GSU), comprising a startup fund jointly provided by the Department of Computer Science and the College of Arts and Sciences, and a Faculty Internal Grant (FIG). M.A. also acknowledges two industrial gifts from Advanced Micro Devices (AMD), Inc. We acknowledge the Georgia State University (GSU) Arctic computing cluster for providing the computational resources used to develop this work.

\subsubsection*{Disclosure of Interests.}
The authors have no competing interests to declare that are relevant to the content of this article.

\clearpage
\bibliographystyle{splncs04}
\bibliography{refs}

\end{document}